\pdfoutput=1
\documentclass[11pt]{article}
\usepackage{lmodern}
\usepackage[margin=1in]{geometry}
\usepackage{amsmath,amssymb,amsthm,mathtools}
\usepackage{booktabs}
\usepackage{enumitem}
\usepackage{graphicx}
\usepackage[colorlinks=true,linkcolor=blue,citecolor=blue,urlcolor=blue]{hyperref}
\usepackage{xcolor}
\usepackage[round]{natbib}

\newtheorem{theorem}{Theorem}
\newtheorem{proposition}[theorem]{Proposition}
\newtheorem{corollary}[theorem]{Corollary}
\newtheorem{lemma}[theorem]{Lemma}
\theoremstyle{definition}
\newtheorem{definition}[theorem]{Definition}
\newtheorem{example}[theorem]{Example}
\theoremstyle{remark}
\newtheorem{remark}[theorem]{Remark}

\newcommand{\E}{\mathbb{E}}
\newcommand{\Var}{\operatorname{Var}}
\newcommand{\Cov}{\operatorname{Cov}}
\newcommand{\1}{\mathbf{1}}
\newcommand{\cX}{\mathcal{X}}
\newcommand{\cA}{\mathcal{A}}

\newcommand{\hL}{\widehat{L}}
\newcommand{\chisq}{\chi^2(Q\,\|\,P)}
\newcommand{\Ltwo}{L^2(P)}
\newcommand{\Ltwoz}{L^2_0(P)}
\newcommand{\ip}[2]{\langle #1,#2\rangle}
\newcommand{\MSE}{\mathrm{MSE}}
\DeclareMathOperator*{\argmin}{arg\,min}

\allowdisplaybreaks
\usepackage{float}
\newfloat{algorithm}{htbp}{loa}
\floatname{algorithm}{Algorithm}
\title{Folds Under Covariate Shift: Sharp Rates for Importance-Weighted Cross-Validation}
\author{
Behraj Khan\\[2pt]
{\small St.\ John's University, New York, NY, United States}\\[2pt]
{\small \href{mailto:behraj.khan@stjohns.edu}{behraj.khan@stjohns.edu}}
}

\date{}
\begin{document}
\maketitle
\begin{abstract}
We study how covariate shift affects the error of importance-weighted cross-validation (IWCV) and the choice of fold count, using the random-label model that underlies the minimax lower bounds of \citet{nachum2026majority}. In that model every classifier has target risk $1/2$, so our sharp rates describe the fluctuation of a specific validation procedure, not the estimation of an informative risk. With fair labels and importance weights of second moment at most $L$, the error is a diagonal term plus a quadratic form in a fold-influence kernel. For empirical risk minimization over any fixed finite binary class we bound this error by $L/n+L/\sqrt{(L+n)(L+n/k)}$ up to a class-dependent constant, and one fixed threshold rule attains this order. At $L=1$ this gives an $O(\sqrt k/n)$ upper bound for finite-class ERM, matching the $\Omega(\sqrt k/n)$ lower bound of \citet{nachum2026majority} in the same model. The proof controls two simultaneous near ties on overlapping training sets. An interval argument extends the upper bound to all real-line thresholds with at most a logarithmic loss. For nearly fair labels, with $|\eta-1/2|\le\epsilon$, the signal adds at most $\epsilon^2$ times the smaller of a constant and a fold-dependent target-side stability term plus $kL/n$, and we exhibit failure at fixed signal strength. Finally, two targets with identical weight laws can have different optimal fold counts. For a constructed learner and every $n=2p$ with $p\ge7$ prime and $p\equiv3\pmod 4$, every selector observing the target only through that law incurs worst-case regret of order $1/n$, a constant fraction of the oracle error.
\end{abstract}
\section{Introduction}
Choosing how much data to hold out for validation affects both the fitted predictors and the dependence among their errors. Under covariate shift, validation also assigns different weights to different parts of the input space. Even when two targets give the weights the same second moment, they can emphasize different pairs of observations whose errors are strongly dependent. We ask whether this difference can reverse the ordering of cross-validation designs.

We measure accuracy by the expected squared difference between the importance-weighted cross-validation estimate and the target risk of the predictor fitted on the entire source sample. The fold count minimizes this expectation for a specified source, target and learner. This is an oracle comparison. It does not assume that one can select the best design from one observed sample.

\paragraph{Scope.}
Most of our results are stated in the random-label model, in which labels are fair coins independent of the inputs. This is the model in which \citet{nachum2026majority} prove that no ERM attains $O(1/n)$ minimax error, and it isolates the dependence between folds created by data reuse. It is not a model of informative prediction: every classifier then has risk $1/2$, and a constant estimate is exact. Our rates therefore describe how much a specific validation procedure fluctuates, and we do not claim that they describe IWCV when labels carry signal. Section~\ref{sec:near} shows how far the calculation extends and where it breaks.

\paragraph{Two questions.}
First, how large can the error be for a specified design? Write $m=n/k$ and $L=1+C$, where $C$ bounds the chi-square divergence. For $L\le m$ the worst-case order over unrestricted learners is $Lk/n$; the unweighted order $k/n$ is due to \citet{nachum25}, and the new content is the dependence on $L$ and the saturation at $L=m$. For every fixed finite binary class, ERM with a fixed tie order has error at most a class-dependent constant times $L\sqrt{k}/n$, and for $L\le m$ this order is attained up to constants by one threshold rule. Theorems~\ref{thm:finite} and~\ref{thm:line} explain how the geometry of disagreement improves on a general covariance bound. Theorem~\ref{thm:near} and Proposition~\ref{prop:stab} quantify how far the fair-label calculation extends.

Second, what can a selector infer from the weight distribution? The worst-case envelope for each design does not determine the best design for a specific target. Section~\ref{sec:regret} gives a two-target minimax calculation for a single constructed rule. Section~\ref{sec:reverse} exhibits the same ambiguity for threshold ERM at six observations, including informative labels.

\paragraph{Contributions.}
\begin{enumerate}[leftmargin=*,itemsep=1pt]
\item An exact kernel representation of the fair-label IWCV error (Theorem~\ref{thm:kernel}) and an operator form of the fold-covariance bounds of \citet[Lemma~4.5]{nachum25} (Theorem~\ref{thm:spectrum}).
\item A uniform upper bound of order $L/n+T$ for every fixed finite-class ERM with fixed priority, with a matching lower bound for one threshold rule (Theorem~\ref{thm:finite}), and an extension to all real-line thresholds with a logarithmic loss for $L<m$ (Theorem~\ref{thm:line}).
\item A near-fair extension whose signal term carries a fold-dependent stability factor (Theorem~\ref{thm:near}, Proposition~\ref{prop:stab}), and an example where a fixed signal leaves a non-vanishing error.
\item Two limitation results for selectors that see only the law of $w(X)$: an exact minimax regret for a constructed learner (Theorem~\ref{thm:regret}) and a computer-assisted reversal for threshold ERM at $n=6$ (Theorem~\ref{thm:reversal}).
\end{enumerate}

\paragraph{Relation to previous work.}
\citet{arlot2010survey} review cross-validation for model selection. \citet{shimodaira2000improving} introduced likelihood weighting under covariate shift, \citet{sugiyama2007iwcv} develop importance-weighted cross-validation, and \citet{cortes2010learning} analyze learning with importance weights. Minimax theory of learning under shift measures difficulty by quantities such as transfer exponents and second moments of the likelihood ratio \citep{kpotufe2021marginal,ma2023optimally}; we study validation rather than learning. \citet{xu} study prediction error when target covariates are observed without outcomes. We assume the population density ratio is known and ask how the assignment of its values to inputs affects the best validation design.

Classical guarantees for cross-validation rest on algorithmic stability \citep{kearns1999algorithmic,blum1999beating,bousquet2002stability}. \citet{kale2011cross} and \citet{kumar2013near} bound the MSE of $k$-fold CV through mean-square and loss stability; \citet{nachum2026majority} show that such bounds are loose for the majority rule. The dependence of V-fold variance on V is analyzed by \citet{burman1989comparative} and, for least-squares density estimation, by \citet{arlot2016choice}. Central limit theorems and variance components for $k$-fold CV are given by \citet{austern2025asymptotics} and \citet{bayle2020cross}. \citet{mcalinn2025optimal} choose the hold-out size by a utility that penalizes evaluation uncertainty.

\citet{bg} use the three eigenvalues of the observation-level error covariance matrix to study unbiased variance estimation. \citet[Lemma~4.5]{nachum25} bound the fold covariance by $-1/[4(n-m)]\le\Cov(\hL_1,\hL_2)\le\sigma^2_{n-m}+1/(4m)$, via the minimal pairwise inner product of $k$ vectors. Our Theorem~\ref{thm:spectrum} applies the same eigenvalue argument to every test function, which yields an operator bound on the kernel; at $w\equiv1$ it recovers their bounds in the fair-label case. \citet{bates} distinguish prediction error estimands and discuss dependence from repeated data use. \citet{os} derive a finite-sample variance identity for cross-validated estimates; their pair constants, such as the covariance $\kappa$ between the two orientations of the validation--training pair interaction, are close relatives of our kernel form $\ip{w}{Kw}$. Our focus is the target-dependent quadratic form and its rates for specific learner classes.

\citet{nachum25} introduce a stability and covariance decomposition and exhibit unweighted learners with error $\Omega(k/n)$. \citet{nachum2026majority} obtain an unweighted $\Omega(\sqrt{k}/n)$ lower bound in their ERM framework, by reduction to majority on a one-point random-label distribution. We take these exponents as benchmarks. Our contribution is a uniform finite-class upper bound in the same random-label model, with explicit second-moment dependence, including the transition at $L=m$, and a matching example. The matching example uses one fixed ERM rule. The unrestricted worst case allows the learner to vary with the design. Concurrently, \citet{young2026memorization} extends the framework of \citet{nachum2026majority} to dependent data; among other results, an adversarial learner there extrapolates according to the parity of the training size, a device close to the learner of Theorem~\ref{thm:regret}, and the worst case for majority over label laws is shown, partly by numerical quadrature, to be tilted away from fair labels.
\section{Setup}
\label{sec:setup}

\paragraph{Data and shift.}
Examples $z_j=(x_j,y_j)$, $j=1,\dots,n$, are i.i.d.\ with $x_j\sim P$ and
$y_j\in\{0,1\}$. The target marginal $Q$ satisfies $Q\ll P$, with
$w=dQ/dP\in\Ltwo$. Then $\E_P[w]=1$ and $\chisq=\E_P[w^2]-1$. A function
$w\ge0$ with $\E_P w=1$ is called an \emph{admissible density ratio}. We write
$\ip{f}{h}=\E_P[fh]$, $\|f\|^2=\ip{f}{f}$, $\Ltwoz=\{f\in\Ltwo:\E_P f=0\}$, and
$\Pi$ for the orthogonal projection onto $\Ltwoz$. With $v=w-1\in\Ltwoz$,
\begin{equation}
\label{eq:chi}
  \chisq=\|v\|^2 .
\end{equation}

The source and target share the conditional probability $\eta(x)=\Pr(Y=1\mid X=x)$. Write $r_h(x)=\eta(x)(1-h(x))+(1-\eta(x))h(x)$ and $L_Q(h)=\int r_h\,dQ$. We assume standard Borel input spaces and measurable prediction rules.
\paragraph{Random-label model.} Except in Sections~\ref{sec:near}, \ref{sec:reverse} and Appendix~\ref{sec:general}, $y_j$ is a fair coin independent of $x_j$
($\eta\equiv\frac12$), as in the sharp examples of \citet{nachum2026majority}.
Write $s_j=2y_j-1\in\{\pm1\}$.

\paragraph{Algorithm, folds and IWCV.}
$\cA$ is a deterministic, permutation-invariant map from samples to
hypotheses $h:\cX\to\{0,1\}$. Let $k\ge2$, $k\mid n$, $m=n/k$, with blocks
$I_i=\{(i-1)m+1,\dots,im\}$. Let $h_{-i}=\cA(S_{-i})$ be trained without
block $i$, and for $j\in I_i$ let $e_j=\1\{h_{-i}(x_j)\neq y_j\}$. The fold and
CV estimates are
\[
  \hL^w_i=\frac1m\sum_{j\in I_i}w(x_j)e_j,\qquad
  \hL^w_{\mathrm{CV}}=\frac1k\sum_{i=1}^k\hL^w_i .
\]
$w\equiv1$ gives ordinary CV. The estimand is $L_Q(\cA(S^n))$, the target
risk of the algorithm trained on all $n$ points; in the random-label model it
equals $\frac12$ almost surely. Define
$\MSE^w_{\mathrm{CV}}(\cA,k)=\E[(\hL^w_{\mathrm{CV}}-L_Q(\cA(S^n)))^2]$.

Write $\mathcal K_n=\{k\ge2:k\mid n\}$, including leave-one-out, and use $k^\star(w)$ for the set of minimizers over $\mathcal K_n$.

Write $M_k(w)=\MSE^w_{\mathrm{CV}}(\cA,k)$. We always assume known population weights.

\paragraph{Practical weight modifications.}
In practice IWCV is often run with flattened weights $w^\lambda$, $0\le\lambda\le1$ \citep{shimodaira2000improving,sugiyama2007iwcv}, truncated weights \citep{ionides2008truncated,ma2023optimally}, or self-normalized weights. Flattening and truncation followed by renormalization by the population mean produce another admissible density ratio, so the fair-label results below apply to the IWCV estimate of the corresponding modified target; they say nothing about the bias that the modification introduces relative to $Q$. Self-normalization introduces a random denominator and is not covered (see the end of Section~\ref{sec:kernel}).
\section{A kernel for dependence between folds}\label{sec:kernel}
We now impose fair labels. The key simplification is that each validation error has conditional mean $1/2$, even after fixing its input and fitted predictor.
\paragraph{Signed errors.} Let $\sigma_{-i}=2h_{-i}-1$, a $\{\pm1\}$-valued
function, and $u_j=1-2e_j=s_j\,\sigma_{-i}(x_j)$ for $j\in I_i$.

\begin{definition}[Fold-influence kernel]
\label{def:kernel}
Fix $a\in I_1$ and $b\in I_2$. The \emph{fold-influence kernel} is
\[
  K_{n,k}(x,x')=\E\bigl[u_a\,u_b \,\big|\, x_a=x,\;x_b=x'\bigr],
\]
defined $P\otimes P$-almost everywhere. We write $K$ when $n,k$ are fixed, and
also write $K$ for the integral operator $(Kf)(x)=\int K(x,x')f(x')\,dP(x')$ on
$\Ltwo$. Let $\bar K=\ip{1}{K1}$ and $g=K1-\bar K=\Pi K1$.
\end{definition}

\begin{lemma}[Basic properties]
\label{lem:props}
(a) $K$ does not depend on the choice of $a\in I_1$, $b\in I_2$.
(b) $|K|\le1$ and $K(x,x')=K(x',x)$, $P\otimes P$-a.e.
(c) $K$ depends on $P$, $\cA$, $n$ and $k$, but not on $Q$.
(d) The operator $K$ is self-adjoint and Hilbert--Schmidt with
$\|K\|_{\mathrm{op}}\le1$; $g\in\Ltwoz$ and $\|g\|\le1$.
\end{lemma}

\begin{proof}
(a) Permuting indices within $I_1$ and within $I_2$ leaves the joint law of the
sample unchanged, and leaves every $h_{-i}$ unchanged because $\cA$ is
permutation-invariant. (b) $|u_au_b|=1$. For symmetry, apply the permutation
that exchanges $I_1$ and $I_2$ via a bijection and its inverse that map $a\mapsto b$,
$b\mapsto a$. It preserves the law of the sample and maps $h_{-1}$ to $h_{-2}$
and vice versa. Hence $(x_a,u_a,x_b,u_b)$ and $(x_b,u_b,x_a,u_a)$ have the same
law. (c) The expectation involves only the source sample. (d) $K$ is bounded on
a probability space, so $K\in L^2(P\otimes P)$ and
$\|K\|_{\mathrm{op}}\le\|K\|_{L^2(P\otimes P)}\le1$. Self-adjointness follows
from (b). $\E_P g=\ip{1}{K1}-\bar K=0$, and $\|g\|^2=\|K1\|^2-\bar K^2\le1$.
\end{proof}
\begin{theorem}[Kernel representation of the IWCV error]
\label{thm:kernel}\leavevmode\\
In the random-label model, let $\cA$ be deterministic and
permutation-invariant, let $w\in\Ltwo$ be an admissible density ratio, and
let $k\mid n$. Then
\begin{align}
  \Var(\hL^w_i)&=\frac{1+2\chisq}{4m},\qquad
  \Cov(\hL^w_1,\hL^w_2)=\tfrac14\ip{w}{Kw},\label{eq:varcov}\\
  \MSE^w_{\mathrm{CV}}(\cA,k)&=\frac{1+2\chisq}{4n}+\frac{k-1}{4k}\ip{w}{K_{n,k}w}.
  \label{eq:main}
\end{align}
\end{theorem}

\begin{proof}
\emph{Variance.} Condition on $S_{-i}$, which fixes $h_{-i}$. For $j\in I_i$,
$y_j$ is a fair coin independent of $(x_j,S_{-i})$, so
$\Pr(e_j=1\mid x_j,S_{-i})=\frac12$. The variables $U_j=w(x_j)e_j$, $j\in I_i$,
are i.i.d.\ given $S_{-i}$, with $\E[U_j\mid S_{-i}]=\frac12\E_Pw=\frac12$ and
$\E[U_j^2\mid S_{-i}]=\frac12\E_Pw^2=\frac12(1+\chisq)$. Hence
$\E[\hL^w_i\mid S_{-i}]=\frac12$ and
$\Var(\hL^w_i\mid S_{-i})=\frac1m\bigl(\frac12(1+\chisq)-\frac14\bigr)
=\frac{1+2\chisq}{4m}$. Since the conditional mean is constant, the law of
total variance gives the first identity in~\eqref{eq:varcov}, and
$\E\hL^w_i=\frac12$.

\emph{Covariance.} Since $e_j=\frac12(1-u_j)$,
\[
  \hL^w_i=\tfrac12\overline W_i-\tfrac12T_i,\qquad
  \overline W_i=\frac1m\sum_{j\in I_i}w(x_j),\quad
  T_i=\frac1m\sum_{j\in I_i}w(x_j)u_j .
\]
Two facts are used. (F1) For $j\in I_i$, $s_j$ is independent of
$(x_1,\dots,x_n)$ and of $S_{-i}$, and $\E s_j=0$. (F2) $\sigma_{-i}$ is a
function of $S_{-i}$. Then:
\begin{itemize}[leftmargin=*]
\item $\Cov(\overline W_1,\overline W_2)=0$, since the two depend on disjoint
blocks of i.i.d.\ inputs.
\item $\E T_i=0$, since $u_j=s_j\sigma_{-i}(x_j)$ and, by (F1)--(F2), $s_j$ is
independent of $w(x_j)\sigma_{-i}(x_j)$.
\item $\Cov(\overline W_1,T_2)=\frac1m\sum_{b\in I_2}
\E[\overline W_1\,w(x_b)\sigma_{-2}(x_b)\,s_b]=0$, since by (F1)--(F2) $s_b$
is independent of $(\overline W_1,x_b,S_{-2})$. Symmetrically,
$\Cov(T_1,\overline W_2)=0$.
\item $\Cov(T_1,T_2)=\E[T_1T_2]=\frac1{m^2}\sum_{a\in I_1}\sum_{b\in I_2}
\E[w(x_a)w(x_b)u_au_b]$. Conditioning on $(x_a,x_b)\sim P\otimes P$ and using
Lemma~\ref{lem:props}(a), each summand equals
$\E[w(x_a)w(x_b)K(x_a,x_b)]=\ip{w}{Kw}$. The integrand is integrable because
$|K|\le1$ and $w\in\Ltwo$.
\end{itemize}
Hence $\Cov(\hL^w_1,\hL^w_2)=\frac14\Cov(T_1,T_2)=\frac14\ip{w}{Kw}$.

\emph{MSE.} The estimand equals $\frac12=\E\hL^w_{\mathrm{CV}}$, so
$\MSE^w_{\mathrm{CV}}=\Var(\hL^w_{\mathrm{CV}})$. Permuting blocks preserves
the joint law of $(\hL^w_1,\dots,\hL^w_k)$ because $\cA$ is
permutation-invariant. Hence
$\Var(\hL^w_{\mathrm{CV}})=\frac1k\Var(\hL^w_1)+\frac{k-1}{k}
\Cov(\hL^w_1,\hL^w_2)$, and~\eqref{eq:main} follows with $mk=n$.
\end{proof}

\paragraph{Centering and normalization.}
For fair labels, subtracting $c(\bar w-1)$ from IWCV, where $\bar w=n^{-1}\sum_jw(x_j)$, gives MSE
\[
 \frac{1+\chisq}{4n}+\frac{(1/2-c)^2\chisq}{n}
 +\frac{k-1}{4k}\ip{w}{Kw}.
\]
Indeed the signed-error term is uncorrelated with every square-integrable function of the inputs by conditioning on all inputs. Taking $c=1/2$ removes $\chisq/(4n)$ from ordinary IWCV for every design, preserving all fold comparisons. This choice uses $\E[e_j\mid x_j,S_{-i}]=1/2$, which holds only under fair labels; with informative labels the optimal control-variate coefficient depends on the unknown conditional error rate. Global self-normalization instead divides IWCV by $\bar w$. With fallback $1/2$ at zero total weight its MSE is
$\E[\1\{\bar w>0\}(\sum_j w(x_j)u_j/\sum_j w(x_j))^2]/4$, taking the ratio as zero at zero. This is not of the form~\eqref{eq:main}: the cross term between folds $a,b$ becomes $\E[w(x_a)w(x_b)u_au_b/(\sum_j w(x_j))^2]$, in which the denominator depends on every input, so conditioning on $(x_a,x_b)$ alone no longer reduces it to $K(x_a,x_b)$. Normalizing within each fold introduces separate denominators with the same difficulty. We do not analyze either.
\section{Sharp worst-case order for unrestricted learners}\label{sec:rate}
\begin{theorem}[Spectral bounds]\label{thm:spectrum}
In quadratic form order on $L^2(P)$,
\[
 -\frac{I}{n-m}\preceq K_{n,k}\preceq \frac{I}{m}.
\]
In particular $\|K_{n,k}\|_{\rm op}\le 1/m$.
\end{theorem}
\begin{proof}
For real $f\in L^2(P)$ define $T_i(f)=m^{-1}\sum_{j\in I_i}f(x_j)u_j$. Conditioning on the training sample and validation inputs gives mean zero; distinct validation points in one fold have independent fair signs, so only diagonal terms survive and the second moment is $a=\|f\|^2/m$. For distinct folds the cross moment is $b=\ip{f}{Kf}$ by the same conditioning on a pair of inputs as in Theorem~\ref{thm:kernel}. The covariance matrix of the $k$ statistics is $(a-b)I+bJ$, with eigenvalues $a-b$ and $a+(k-1)b$. Both are nonnegative. The claim follows since $m(k-1)=n-m$.
\end{proof}

\begin{remark}[Relation to \citet{nachum25}]
At $f\equiv1$ this is the eigenvalue argument of \citet[Lemma~4.5]{nachum25}, and with~\eqref{eq:varcov} it gives $-1/[4(n-m)]\le\Cov(\hL_1,\hL_2)\le1/(4m)$, their bounds with zero loss variance. The extension is that the same bounds hold for every test function, which is what controls $\ip{w}{Kw}$ for a nonconstant $w$.
\end{remark}

\begin{theorem}[Worst-case IWCV error]\label{thm:rate}
Fix $n,k$ and $C\ge0$. Let $R_{n,k}(C)$ be the supremum of the fair-label IWCV MSE over input laws, deterministic permutation-invariant learners and density ratios with $\chisq\le C$. Put
$V=(1+2C)/(4n)$, $H=\min\{1,(1+C)/m\}$ and $\alpha_k=(k-1)/(4k)$. Then
\[
 V+\alpha_k e^{-2}H\ \le\ R_{n,k}(C)\ \le\ V+\alpha_k H.
\]
The lower bound already holds with $P$ uniform on $[0,1]$.
\end{theorem}
\begin{proof}
Theorem~\ref{thm:spectrum} bounds $\ip{w}{Kw}$ by $(1+C)/m$. Since $|K|\le1$ and $w\ge0$ integrates to one, the same form is at most one. Apply~\eqref{eq:main}.

For the converse, partition $[0,1]$ into $m$ equal cells. At a query $x$ return the signed prediction given by the product of the training label signs in its cell, with empty product one. Convert this sign to a binary prediction. If $x_a,x_b$ are in different cells, the factor $s_a$ in $u_a$ occurs nowhere else in $u_au_b$, so conditional expectation gives zero. If they share a cell, $s_a,s_b$ and all signs from the common training data occur twice. The remaining signs occur once and belong to the other $2(m-1)$ points of the two validation blocks in that cell. Averaging over labels and inputs therefore gives
\[
 K(x,x')=\rho_m\,\1\{x,x'\text{ in the same cell}\},\quad
 \rho_m=(1-1/m)^{2(m-1)},\quad \rho_1=1.
\]
For $m>1$, $\log(1+1/(m-1))\le1/(m-1)$ implies $\rho_m\ge e^{-2}$. Writing $q_j$ for target cell masses yields $\ip{w}{Kw}=\rho_m\sum_jq_j^2$.

When $m>1$ and $C\le m-1$, let $q$ mix the uniform cell law with a point mass on cell one, giving the latter coefficient $\sqrt{C/(m-1)}$. Use constant weights $m q_j$ within cells. Then $m\sum_j q_j^2=1+C$, so the divergence is $C$ and $\sum_jq_j^2=H$. For $C\ge m-1$ use $w=(1+C)\1_{[0,1/(1+C)]}$, supported up to null sets inside cell one. This also handles $m=1$. The divergence is again $C$ and the cell mass sum of squares is one. Substitution completes the proof.
\end{proof}

The learner in the construction may depend on the fixed design through $m$. The theorem compares worst cases separately for each design. For fixed $C$ the worst-case error has order $k/n$, including order one for leave-one-out; the unweighted order $k/n$ was established by \citet[Corollary~4.15]{nachum25} with a different construction, and the new content of Theorem~\ref{thm:rate} is the explicit dependence on $C$ and the saturation of the dependence term at $1+C\ge m$, while the weight variance continues to grow. The cell construction also gives $\|K\|_{\rm op}=\rho_m/m$ by taking a cell indicator, proving the order of the upper spectral bound. It does not establish tightness of the negative spectral endpoint.
\section{A sharp rate for finite threshold ERM}\label{sec:finite}
The parity learner can use a different cell partition at every sample size. We next keep the hypothesis class and tie order fixed. Throughout this section labels are fair, $L=1+C$, and $\lesssim$ hides an absolute constant unless a subscript indicates dependence. Define
\[
 T=\frac{L}{\sqrt{(L+n)(L+m)}}.
\]
\begin{theorem}[Finite-class upper bound and threshold lower bound]\label{thm:finite}
For empirical risk minimization over a fixed set of $d$ binary classifiers with ties resolved by a fixed priority list, every source law $P$ and every shift with $\chisq\le C$ satisfy
\[
 |\ip{w}{Kw}|\le c\binom d2^2\, T
\]
for an absolute constant $c$. For the four thresholds on $\{0,1,2\}$ with priority $111,000,011,001$, there are source and target laws with $\chisq\le C$ and $\ip{w}{Kw}\gtrsim T$. Consequently for this single ERM rule
\[
 \sup_{P,Q:\,Q\ll P,\ \chisq\le C}\MSE^w_{\rm CV}(\cA,k)
 \asymp \frac{L}{n}+T.
\]
\end{theorem}
For $L\le m$, this gives order $L\sqrt{k}/n$, compared with $Lk/n$ in Theorem~\ref{thm:rate}. At $L=1$ it is an $O(\sqrt k/n)$ upper bound for every fixed finite-class ERM in the random-label model, matching the order of the $\Omega(\sqrt k/n)$ lower bound of \citet{nachum2026majority} in that model. For $m\le L\le n$ the threshold rate is of order $\sqrt{L/n}$, and above $n$ the diagonal term dominates. The source in the lower bound can depend on $C$. The factor $\binom d2^2$ comes from a union over pairs of candidate winners; we do not know whether any polynomial dependence on $d$ is necessary, and the bound gives no uniform result for classes that grow with $n$. Section~\ref{sec:line} removes the dependence on $d$ for thresholds on the real line.

\paragraph{Two auxiliary facts.}
Let $Z_j(p)$ denote a sum of $j$ independent variables taking values $1,-1,0$ with probabilities $p/2,p/2,1-p$. Then
\begin{equation}\label{eq:atom}
 \sup_t\Pr(Z_j(p)=t)\lesssim(1+jp)^{-1/2}.
\end{equation}
Indeed, conditional on the number $N$ of nonzero steps, the largest probability is at most a constant times $(1+N)^{-1/2}$ by the central binomial coefficient bound. For $jp\ge1$, Chebyshev's inequality gives $\Pr(N<jp/2)\le4/(jp)\le4(jp)^{-1/2}$, and for $jp<1$ the claim is immediate. Shortening a walk by one step costs only a constant: for $j\ge1$ and $q\le1$, $1+(j-1)q-\frac12(1+jq)=\frac12+(\frac j2-1)q\ge\frac12(1-q)\ge0$, so $(1+(j-1)q)^{-1/2}\le\sqrt2\,(1+jq)^{-1/2}$.

\begin{lemma}[Symmetric unimodal sequences]\label{lem:unimodal}
Call a probability mass function on $\mathbb Z$ \emph{symmetric unimodal} if it is even and nonincreasing in $|j|$.
(a) Convolutions of symmetric unimodal mass functions are symmetric unimodal.
(b) If $f,g\ge0$ are both nonincreasing in $|j|$ on $\{-R,\dots,R\}$, then $\sum_{|j|\le R}f_jg_j\ge(2R+1)^{-1}\sum_{|j|\le R}f_j\sum_{|j|\le R}g_j$.
\end{lemma}
\begin{proof}
(a) A symmetric unimodal mass function is a mixture, with nonnegative coefficients, of the uniform laws $U_r$ on $\{-r,\dots,r\}$, $r\ge0$: the coefficient of $U_r$ is $(2r+1)(f_r-f_{r+1})$. Convolution is bilinear, so it suffices that $U_r*U_s$ is symmetric unimodal. Its mass at $j$ counts the pairs $(i,j-i)$ with $|i|\le r$, $|j-i|\le s$, which is $\#\bigl([-r,r]\cap[j-s,j+s]\cap\mathbb Z\bigr)$, an even function of $j$ that does not increase as $|j|$ grows. Mixtures of symmetric unimodal functions are symmetric unimodal.
(b) For every pair $i,j$, $(f_i-f_j)(g_i-g_j)\ge0$, because both differences have the sign of $|j|-|i|$ or vanish. Summing over all pairs in $\{-R,\dots,R\}^2$ gives $2(2R+1)\sum f_jg_j-2\sum f_j\sum g_j\ge0$.
\end{proof}

\begin{proof}[Proof of Theorem~\ref{thm:finite}, upper bound]
Condition on all inputs and all labels except $s_a,s_b$. Let $\Delta_b(x_a)$ be half the change in signed prediction at $x_a$ when $s_b$ changes from $-1$ to $+1$ in the training sample excluding fold one. Define $\Delta_a(x_b)$ symmetrically. Since $u_a=s_a\sigma_{-1}(x_a)$ depends on $s_b$ but not on $s_a$ through $\sigma_{-1}$, and symmetrically for $u_b$, averaging over the two independent signs gives
\[
 \E[u_a u_b\mid X^n,(s_j)_{j\ne a,b}]=\Delta_b(x_a)\Delta_a(x_b).
\]
A nonzero first difference requires two winning hypotheses $h,h'$, one for each sign. Their disagreement set $D$ must contain both inputs. They differ at the query, and if they agreed at the flipped point their relative order could not reverse under fixed priority. Let $c_h,c_{h'}$ be their mistake counts on the training sample with the flipped point removed. Since $h,h'$ differ at $x_b$, if $h$ wins at $s_b=-1$ and $h'$ at $s_b=+1$ then $h(x_b)=0$, $h'(x_b)=1$ (the other assignment gives the contradictory pair $c_h+1\le c_{h'}$ and $c_{h'}+1\le c_h$), and the two winning conditions give $c_h\le c_{h'}+1$ and $c_{h'}\le c_h+1$. The same argument gives another pair with disagreement set $E$ for the second difference.

Fix these two candidate pairs before sampling. Put $p=P(D\cap E)$. Conditional on the two focal inputs, the first reduced mistake difference $c_h-c_{h'}$ has law $Z_{n-m-1}(P(D))$ by fairness, since each point outside $D$ contributes zero and each point in $D$ contributes an independent fair sign. Reveal that entire reduced sample. It contains the shared observations outside $I_1\cup I_2$. The second difference is now a fixed offset plus a sum over the $m-1$ fresh points of fold one other than $a$, with law $Z_{m-1}(P(E))$. Each required interval has at most three integer values. Thus by~\eqref{eq:atom} the joint probability of the two near ties is at most
\[
 \frac{c}{\sqrt{(1+np)(1+mp)}},
\]
using $P(D),P(E)\ge p$, $n-m\ge n/2$, and the one-step shortening bound after~\eqref{eq:atom}, which also covers $m=1$. Integration with the weights restricts both focal inputs to $D\cap E$, contributing $Q(D\cap E)^2\le\min(1,Lp)$ by Cauchy--Schwarz. The ratio
\[
 \frac{\min(1,Lp)}{\sqrt{(1+np)(1+mp)}}
\]
is maximized at $p=1/L$, with value $T$: for $p\le1/L$ the logarithmic derivative of $Lp/\sqrt{(1+np)(1+mp)}$ is $1/p-n/(2(1+np))-m/(2(1+mp))>0$, and for $p\ge1/L$ the ratio decreases. Sum over at most $\binom d2^2$ choices of pairs, using $|\Delta|\le1$.
\end{proof}

\begin{proof}[Proof of Theorem~\ref{thm:finite}, lower bound]
Give the right endpoint $2$ source mass $p=1/(2L)$ and target mass $1/2$, placing all remaining mass at $0$. Then $\chisq=(L-1)^2/(2L-1)\le C$. For nested hypotheses a positive label flip favors exactly the hypotheses predicting one at the flipped point. Their relative order within that group is unchanged, as is the order within the other group. A switch can therefore only move the winner from a hypothesis predicting zero at the flipped point to one predicting one there, and for nested thresholds the latter dominates the former pointwise. Both differences above are nonnegative, so we can restrict attention to $x_a=x_b=2$, of target pair mass $1/4$.

For these focal inputs let $S,U,V$ be the signed label sums at $2$ among the $n-2m$ shared observations and the two private blocks of size $m-1$, respectively. They are independent lazy walks with step parameter $p$. If $S+U=S+V=0$ and the signed sums at $0$ in both training sets are nonpositive, both differences equal one. Indeed a negative focal sign selects $000$ and a positive sign selects a hypothesis predicting one at $2$ (possibly $111$ if the sum at $0$ is zero). Conditional on inputs and labels at $2$, the latter two nonpositivity conditions hold jointly with probability at least $1/4$. To see this, condition on the common signed sum at $0$. Both conditional probabilities are decreasing functions of the common sum and hence positively correlated: for decreasing $f,g$ and independent copies $Z,Z'$, the product $(f(Z)-f(Z'))(g(Z)-g(Z'))$ is nonnegative. Each marginal is at least $1/2$ by sign symmetry.

It remains to lower bound $\Pr(S+U=S+V=0)$. Write $s_j=\Pr(S=j)$ and $u_j=\Pr(U=j)$ locally. Each step law $(p/2,1-p,p/2)$ is symmetric unimodal because $p\le1/2$, so by Lemma~\ref{lem:unimodal}(a) these mass functions are symmetric unimodal. Set $R=\lceil2\sqrt{1+mp}\rceil$ and $B=\lceil2\sqrt{1+np}\rceil$, so $R\le B$. Chebyshev gives mass at least $3/4$ to $[-R,R]$ for $U$ and to $[-B,B]$ for $S$. Since $s$ is nonincreasing in $|j|$, its average over $[-R,R]$ is at least its average over $[-B,B]$, so $\sum_{|j|\le R}s_j\ge(3/4)(2R+1)/(2B+1)$. Thus, using that $U$ and $V$ are i.i.d.\ and symmetric,
\[
 \Pr(S+U=S+V=0)=\sum_j s_j u_j^2
 \ge\frac{\sum_{|j|\le R}s_j}{2R+1}\sum_{|j|\le R}u_j^2
 \ge\frac{3/4}{2B+1}\cdot\frac{(3/4)^2}{2R+1}
 \gtrsim T .
\]
The first inequality is Lemma~\ref{lem:unimodal}(b) with $f=s$, $g=u^2$. The second uses Cauchy--Schwarz, $\sum_{|j|\le R}u_j^2\ge(\sum_{|j|\le R}u_j)^2/(2R+1)$. This proves the dependence lower bound. For the MSE, $1+2\chisq$ is comparable to $L$ for this pair of laws, and $(k-1)/(4k)\ge1/8$. Apply~\eqref{eq:main}.
\end{proof}

\paragraph{Stability and class size.}
The product of the two label-flip differences measures reciprocal sensitivity. In particular $|\ip{w}{Kw}|$ is at most the probability that flipping one training sign changes the prediction at the opposite query when both focal inputs have law $Q$ and the remaining observations have the source law. This follows by bounding the other difference by one. A one-sided stability estimate discards the second near tie. Retaining both yields the additional private-block factor at a cost of at most $\binom d2^2$ pair choices.
\section{Thresholds on the real line}\label{sec:line}
For a nested class the two focal inputs determine an interval of observations on which the competing predictions must differ. Conditioning outside that interval avoids a union over thresholds. Consider all $h_t(x)=\1\{x\ge t\}$ with constant rules included. Use a fixed preference among tied minimizers for which a measurable preferred minimizer exists on every finite sample (for example, take the largest minimizing cut, allowing $+\infty$ for the zero rule). The order must be independent of labels.

\begin{theorem}[A bound independent of grid size]\label{thm:line}
For fair labels and $\E_P w^2\le L$, threshold ERM on the real line satisfies
\[
 |\ip{w}{Kw}|\lesssim
 \begin{cases}
 L(1+\log(m/L))/\sqrt{nm},&1\le L\le m,\\
 \sqrt{L/n},&m<L\le n,\\
 1,&L>n .
 \end{cases}
\]
The same bound holds for any fixed subfamily with a well-defined fixed priority. The constants are absolute and allow atoms in $P$.
\end{theorem}
\begin{proof}
Fix focal values $x,x'$ and write $I=[\min(x,x'),\max(x,x')]$, $p=P(I)$. As in Theorem~\ref{thm:finite}, a nonzero difference requires a switch between two classifiers differing at both focal inputs. By nesting, one predicts zero throughout $I$ and the other one throughout $I$: thresholds are nondecreasing, so a rule predicting one at the smaller focal input and zero at the larger is impossible. Let $G_0$ and $G_1$ be these two groups. Within each group the mistake count on $I$ is the same for all members, so the members are ranked by their mistake count outside $I$. The overall preferred minimizer, if it lies in $G_0$, is a minimizer of the total count within $G_0$ and is preferred among such minimizers by the fixed order restricted to $G_0$; hence it is the preferred minimizer of the outside count within $G_0$, and likewise for $G_1$. These two minimum counts depend only on observations outside $I$. If a group is empty there can be no switch. Otherwise the difference between the two reduced group minima equals the outside difference plus or minus the sum of the label signs inside $I$. A switch requires this difference to lie in $[-1,1]$, as in Theorem~\ref{thm:finite}. Thresholds splitting the interval can prevent a switch but cannot remove this necessary condition.

For the first reduced sample, condition on its inputs and outside labels. Given $N$ points inside $I$, the interval probability is at most $c/\sqrt{1+N}$. Averaging the binomial count gives $c'/\sqrt{1+np}$ as in~\eqref{eq:atom}. Reveal this sample completely. For the other comparison, condition additionally on fresh inputs and their outside labels. The inside signs of the $m-1$ fresh points remain independent. The shared inside sum is now fixed, and the outside minimum difference is fixed as well. The second conditional probability is at most $c'/\sqrt{1+mp}$. Thus
\[
 |K(x,x')|\le c H(p),\qquad H(z)=[(1+nz)(1+mz)]^{-1/2}.
\]
Let $F^{-1}$ be a quantile map for $P$, and set $f(u)=w(F^{-1}(u))$ on $(0,1)$, extended by zero elsewhere. The closed interval between the quantiles of $u,v$ has mass at least $|u-v|$ by monotonicity. Since $H$ decreases, it suffices to integrate $f(u)f(v)H(|u-v|)$. For distances at most $a=1/L$, use $\int f(u)f(u+t)\,du\le L$ by Cauchy--Schwarz. For larger distances use $\int f=1$. The result is bounded up to constants by
\[
 2L\int_0^{1/L} H(t)\,dt+H(1/L).
\]
When $L\le m$, integrate $(nt)^{-1/2}$ up to $1/m$ and $1/(t\sqrt{nm})$ thereafter. When $m<L\le n$, use $(nt)^{-1/2}$ throughout. For $L>n$ use $|K|\le1$.
\end{proof}

The two-point lower construction of Theorem~\ref{thm:finite} also works for the largest minimizing cut: on the support the predicted strings are $00,01,11$ in that priority order, so a nonpositive left sum and a strictly positive right sum give $01$, and a strictly negative right sum gives $00$. The same monotonicity and probability argument applies. Thus the bound matches the worst-case order for this rule when $L\ge m$. For $L<m$ a factor $1+\log(m/L)$ remains. The integration step is tight for the pointwise bound $H$, since $w=L\1_{[0,1/L]}$ under a uniform source makes the displayed integral of order $L(1+\log(m/L))/\sqrt{nm}$; removing the logarithm would require a sharper estimate of $K$ itself, not of the integral. This argument uses the ordering of the input line and does not give a general VC dimension bound.

\section{How much label signal can the rate tolerate?}\label{sec:near}
A small bias in the conditional labels changes both the distribution of pivotal comparisons and the target risks being estimated. We separate these two effects. Write $\epsilon=\|\eta-1/2\|_{\infty,P}$ and retain $L,T$ from Section~\ref{sec:finite}.

\begin{theorem}[Nearly fair labels]\label{thm:near}
For a fixed finite class of size $d$ and fixed priority ERM, if $\epsilon\le1/4$ and $\chisq\le C$, then
\[
 M_k(w)\lesssim_d L/n+T+\epsilon^2.
\]
Thus for the threshold rule of Theorem~\ref{thm:finite}, the worst-case rate over $P,Q$ and nonconstant regression functions with $0<\epsilon\le e$ remains $L/n+T$ up to constants whenever $0<e\le1/4$ and $e^2\le L/n+T$.
\end{theorem}
The range $e^2\le L/n+T$ contains the critical window $|\eta-1/2|\asymp n^{-1/2}$ in which the worst case for majority lies \citep{young2026memorization}. Outside it the theorem says only that the signal contributes at most $\epsilon^2$.
\begin{proof}
Let $\mu(x)=2\eta(x)-1$, $\xi_j=s_j-\mu(x_j)$, and put $Z=n^{-1}\sum_jw(x_j)\xi_j\sigma_{-i(j)}(x_j)$, where $i(j)$ contains $j$. With $\bar w=n^{-1}\sum_jw(x_j)$ and full signed predictor $\sigma_S$, since $r_h=(1-\mu\sigma_h)/2$, twice the signed estimation error equals
\begin{equation}\label{eq:signed}
 (\bar w-1)-Z-
 n^{-1}\sum_j w(x_j)\mu(x_j)\sigma_{-i(j)}(x_j)
 +\int\mu\sigma_S\,dQ .
\end{equation}
The first term has second moment at most $C/n$. Since $|\mu|\le2\epsilon$, the last two together have magnitude at most $2\epsilon(\bar w+1)$, with second moment at most $4\epsilon^2(4+C/n)$.

Within a fold, distinct centered residuals give zero cross moment conditional on inputs and training data, and the diagonal contribution to $\E Z^2$ is at most $L/n$. Across folds use the conditioning in Theorem~\ref{thm:finite}. For a sign $s$ of mean $\mu$, $\E[(s-\mu)f(s)]=(1-\mu^2)(f(1)-f(-1))/2$. Consequently the product of the two differences acquires only the factors $1-\mu(x_a)^2$ and $1-\mu(x_b)^2$.

It remains to justify the two concentration estimates. Generate each label independently by using a fair coin with probability $1/2$ and otherwise a Bernoulli variable of parameter $2\eta(x)-1/2\in[0,1]$. For a fixed pair with disagreement mass $q$, the number of fair disagreements in $j$ fresh observations is binomial with parameters $j,q/2$. Conditional on inputs, component choices and all other labels, these disagreements contribute independent fair signs to the mistake difference plus a fixed offset. The proof of~\eqref{eq:atom} therefore gives the same order uniformly over offsets. This applies first to the reduced sample and then to the fresh private block. Integrating and summing as before gives $\E Z^2\lesssim_d L/n+T$. The squared sum bound proves the claim.

For the matching supremum lower bound use the two-point laws of Theorem~\ref{thm:finite} and perturb the label probability at just one support point by a positive amount tending to zero. For each fixed design the finite sum defining MSE is continuous in that probability. The supremum therefore includes the fair-label limit. This does not give a lower bound at every prescribed signal strength.
\end{proof}

The signal term $\epsilon^2$ in Theorem~\ref{thm:near} does not depend on $k$, although the choice of $k$ is where signal matters. The next proposition splits it into a fold-dependent stability part and a fold-level sampling part. Let $q_{-i}=Q(h_{-i}\ne h_S)$ be the target mass on which the hypothesis trained without fold $i$ disagrees with the full-sample hypothesis, and $\bar q_k=k^{-1}\sum_iq_{-i}$.

\begin{proposition}[Fold-dependent signal term]\label{prop:stab}
Under the assumptions of Theorem~\ref{thm:near},
\[
 M_k(w)\lesssim_d \frac Ln+T+\epsilon^2\min\Bigl\{1+\frac Cn,\ \E[\bar q_k^{\,2}]+\frac Lm\Bigr\}.
\]
\end{proposition}
\begin{proof}
Write $B_i=\int\mu\sigma_{-i}\,dQ$ and $A_i=m^{-1}\sum_{j\in I_i}w(x_j)\mu(x_j)\sigma_{-i}(x_j)$. Since $n=km$, the last two terms of~\eqref{eq:signed} equal
\[
 \Bigl[\int\mu\sigma_S\,dQ-\frac1k\sum_iB_i\Bigr]+\frac1k\sum_i(B_i-A_i).
\]
Because $|\sigma_S-\sigma_{-i}|=2\,\1\{h_S\ne h_{-i}\}$ and $|\mu|\le2\epsilon$, we have $|\int\mu(\sigma_S-\sigma_{-i})\,dQ|\le4\epsilon\,q_{-i}$; hence the first bracket has magnitude at most $4\epsilon\bar q_k$. Given $S_{-i}$, the summands of $A_i$ are i.i.d.\ with mean $\E_P[w\mu\sigma_{-i}]=B_i$ and second moment at most $4\epsilon^2\E_Pw^2=4\epsilon^2L$, so $\E(B_i-A_i)^2\le4\epsilon^2L/m$, and by Jensen $\E[(k^{-1}\sum_i(B_i-A_i))^2]\le4\epsilon^2L/m$. Combine with the bounds on $(\bar w-1)$ and $Z$ from the proof of Theorem~\ref{thm:near} through $(a_1+\dots+a_4)^2\le4\sum a_r^2$, and take the smaller of this bound and that of Theorem~\ref{thm:near}.
\end{proof}

The quantity $\E[\bar q_k^{\,2}]$ is a target-weighted hypothesis-stability term; it is the target-side analogue of the squared loss stability of \citet{nachum25}. We have not computed its order in $k$ for any ERM under shift, and we leave that to future work.

\paragraph{Why a fixed signal can change the rate.}
Take $P$ uniform on two inputs, $\eta(0)=1/2-\epsilon$, $\eta(1)=1/2+\epsilon$ for fixed $0<\epsilon\le1/4$, and $Q=\delta_1$. Fit majority over the two constant classifiers with $k=2$ and odd block size. The two independent block majorities disagree with probability $1/2$ because marginal labels are fair. On disagreement, the average target risk of the two fits is $1/2$, whereas the full fit has risk $1/2\pm\epsilon$. On agreement the full majority agrees with both. Each weighted validation average differs from its fitted predictor's target risk by $O(n^{-1/2})$ in $L^2$ by conditional independence and bounded weights. Hence $M_2(w)\to\epsilon^2/2$ at $C=1$. No uniform vanishing fair-label rate extends to this fixed-signal setting. In Proposition~\ref{prop:stab}, $\bar q_2=1/2$ on disagreement and $0$ on agreement, so $\epsilon^2\E[\bar q_2^{\,2}]=\epsilon^2/8$, and $L/m\to0$; the stability term has the order of the limit.

\section{What is lost by observing only the weight law?}\label{sec:regret}
For a fixed source and learner, let $M_k(w)$ denote the MSE and define
$\mathcal R(k,w)=M_k(w)-\min_{j\in\mathcal K_n}M_j(w)$.
A selector may know $n$, the source law, the learner and the distribution of $w(X)$ for $X\sim P$. It has no access to the assignment $x\mapsto w(x)$. It may randomize independently of the sample. We compare its expected regret on two indistinguishable assignments. This question differs from minimizing a worst-case error envelope over $k$.

\paragraph{Motivation.} Rules that set the fold count from the effective sample size $n/\E_P[w^2]=n/L$, or from any other functional of the weight distribution, are weight-law selectors. We are not aware of a published rule of this form for the fold count; the point of this section is that every such rule, however it is designed, cannot be uniformly correct. By~\eqref{eq:main}, $M_k(w)$ depends on $w$ through the quadratic form $\ip{w}{F_kw}$ with $F_k=(k-1)K_{n,k}/k$, which the law of $w(X)$ does not determine unless $K$ is constant. The results below quantify the cost.

\begin{theorem}[Regret from the weight law alone]\label{thm:regret}
There exist a fixed symmetric deterministic learner, a fair-label source and two targets with identical weight laws such that, for every $n=2p$ with $p$ prime and $p\equiv3\pmod4$, the unique optimal counts are $p$ and $2p$. For every such $n$ with $p\ge7$,
\[
 \inf_{\nu}\max_{t\in\{0,1\}}\E_{k\sim\nu}\mathcal R(k,w_t)
 =\frac18\left[2^{-(p-1)}\binom{p-1}{(p-1)/2}\right]^2
 \sim\frac1{2\pi n},
\]
where $\nu$ ranges over weight-law selectors. Relative to either oracle MSE the minimax excess tends to $2/(3\pi)$.
\end{theorem}
\begin{proof}
Take $P$ uniform on $\{0,1\}$ and $Q_t=\delta_t$. Each weight is zero or two with equal probability, giving $\chisq=1$ and a common diagonal term $V=3/(4n)$. The learner uses only the training size $N$ and the training observations. For $N\equiv3\pmod4$ it returns the constant majority prediction. For $N\equiv0$ or $1\pmod4$ it uses the following rule with active input $j=1$ or $0$, respectively. At $j$ it returns the product of all training signs observed at $j$ (empty product one), and elsewhere it returns signed prediction one. At residue two return signed prediction one everywhere.

Choose primes $p\equiv3\pmod4$. There are infinitely many: four times the product of any nonempty finite list of such primes minus one has a prime factor congruent to three modulo four outside the list. The designs $2,p,2p$ exhaust the divisors greater than one. Their training sizes are $p,2p-2,2p-1$, so they use majority, active input one, and active input zero, respectively.

For two folds the training samples are disjoint. The expected product of one sign and its block majority is the probability $a_p$ that the other $p-1$ signs tie, by conditioning on those signs. Independence of blocks gives $K=a_p^2$. For an active-input design the kernel at $(t,t)$ is zero if $t$ is inactive. Otherwise the shared signs cancel, and all $2(m-1)$ private observations must avoid $t$ for a nonzero conditional mean. This gives $2^{-2(m-1)}$. By~\eqref{eq:main}, the exact excesses over $V$ are
\[
\begin{array}{c|ccc}
 &2&p&2p\\ \hline
 Q_0 & a_p^2/8 &0 &(2p-1)/(8p)\\
 Q_1 & a_p^2/8 &(p-1)/(16p)&0 .
\end{array}
\]
Both oracle errors equal $V$, and $a_p^2>0$ makes both optima unique. Under a uniform prior on the two assignments, the expected regret of design $k$ is the column average, so the maximum expected regret of any randomized choice is at least the smallest column average. The column averages are $a_p^2/8$, $(p-1)/(32p)$ and $(2p-1)/(16p)$; the third always exceeds the second, since $2(2p-1)>p-1$, so only the first two need comparing. The sequence $a_p$ decreases in $p$ and $(p-1)/(32p)$ increases; at $p=7$, $a_7=20/64$ and $a_7^2/8=25/2048<6/224=(p-1)/(32p)$. Hence for every $p\ge7$ the smallest column average is $a_p^2/8$, and always choosing two attains it. At $p=3$ the formula fails: $a_3^2/8=1/32$ exceeds the second column average $1/48$. Stirling's formula gives $a_p^2\sim 2/(\pi p)$, proving both limits.
\end{proof}

The sample-size dependence is deliberate: through the training size the learner effectively reads the design, so the construction uses neither the fold count as input nor an ERM rule. It establishes a limitation for the unrestricted class only. In fact for even $n$ and bounded second moment, always choosing two costs at most $O(1/n)$ by Theorems~\ref{thm:spectrum} and~\ref{thm:rate}, so the order cannot be improved uniformly along this sequence. Whether one fixed ERM, even over an artificial finite class, exhibits such a persistent penalty is not addressed here.

\section{Identical weight laws can reverse the optimal design}\label{sec:reverse}
Let $n=6$, $P$ uniform on $\{0,1,2\}$, and fit a minimum-error threshold among $111,011,000,001$, with strings listing predictions in input order. A priority order is a permutation of the four strings used to resolve ties for every fit. For $t\in\{0,2\}$ let
\[
 Q_t=(1-\lambda)P+\lambda\delta_t,\quad
 w_t(x)=1-\lambda+3\lambda\1\{x=t\}.
\]
The weight law has masses $2/3,1/3$ at $1-\lambda,1+2\lambda$, independent of $t$. Both divergences are $2\lambda^2$.
\begin{theorem}[Computer-assisted comparison]\label{thm:reversal}
For $\eta_I=(1/3,1/2,2/3)$ and either $\lambda=7/10$ or $99/100$, the two unique optimal counts are two and three in some order for every one of the 24 priority orders. For $\eta_F=(1/2,1/2,1/2)$ the reversal occurs for exactly 12 orders at each of those coefficients. At $\lambda=1/5$ the priority $111,000,011,001$ gives $k^\star(w_0)=\{2\}$ and $k^\star(w_2)=\{3\}$ under both models.
\end{theorem}
\begin{proof}
Write $\eta(x)=a_x/b$ with $b=2$ or $6$ and $\lambda=r/s$. For an ordered sample $z$, let $A_x$ count validation errors at $x$ across the folds and $B_x=b\,r_{\cA(z)}(x)$ use the full fit. Multiplying the signed estimation error by $6sb$ gives
\[
 D_{k,t}(z)=\sum_{x=0}^2(s-r+3r\,\1\{x=t\})(bA_x-2B_x).
\]
Set $p_z=\prod_{j=1}^6 a_{x_j}^{y_j}(b-a_{x_j})^{1-y_j}$. Since $z$ has probability $p_z/(3b)^6$, the exact comparison is
\[
 \MSE^{w_t}_{\rm CV}(\cA,k)=
 \frac{\sum_z p_z D_{k,t}(z)^2}{(3b)^6(6sb)^2}.
\]
Algorithm~\ref{alg:exact} enumerates all $6^6$ samples. Table~\ref{tab:exact} gives a single-order calculation. Table~\ref{tab:orders} counts the strict winners for every order. The supplementary script checks the stated priority separately and verifies that no ties for the minimum occur.
\end{proof}
\begin{table}[ht]
\centering
\caption{For priority $111,011,000,001$ and $\lambda=99/100$, exact MSE multiplied by $2{,}799{,}360{,}000$ for fair labels and $3{,}061{,}100{,}160{,}000$ for informative labels. The scales clear all denominators.}\label{tab:exact}
\begin{tabular}{r r r r r}
\toprule
&\multicolumn{2}{c}{Fair labels}&\multicolumn{2}{c}{Informative labels}\\
$k$ & $Q_0$ & $Q_2$ & $Q_0$ & $Q_2$\\\midrule
2&\textbf{703109790}&681025464&\textbf{802039597530}&711771838674\\
3&763435648&\textbf{678182392}&858828047852&\textbf{661873748816}\\
6&848454726&825879756&852894340313&805140076217\\\bottomrule
\end{tabular}
\end{table}

\begin{table}[ht]
\centering
\caption{Counts of priority orders by the pair of winning fold counts for $(Q_0,Q_2)$. The first two rows each apply separately to both listed coefficients.}\label{tab:orders}
\begin{tabular}{llrrr}
\toprule
Labels & $\lambda$ & $(2,3)$ & $(3,2)$ & $(2,2)$\\\midrule
Informative & $7/10,99/100$ &12&12&0\\
Fair & $7/10,99/100$ &6&6&12\\
Informative & $1/5$ &4&4&16\\
Fair & $1/5$ &2&2&20\\\bottomrule
\end{tabular}
\end{table}

At $\lambda=1/5$ the two targets permute $(7,4,4)/15$ and have divergence $0.08$. The strict gaps persist in a neighborhood by continuity. Even given the learner and source, a rule using the target only through the law of $w(X)$ under $P$ must fail for one target. For fair labels at $99/100$, exchanging the final two entries in the priority of Table~\ref{tab:exact} makes two folds optimal for both targets. The equality of the $(2,3)$ and $(3,2)$ counts in every row has a structural reason: the map $x\mapsto2-x$, $y\mapsto1-y$ sends the class to itself ($111\leftrightarrow000$, $011\leftrightarrow001$), fixes both label laws, and exchanges $Q_0$ and $Q_2$, so it pairs priority orders with swapped winners. The informative-label conclusion concerns fixed priority lists and does not cover arbitrary data-dependent tie rules.

\paragraph{Size of the effect.} Some reversals are small. In Table~\ref{tab:exact} with fair labels, three folds beat two for $Q_2$ by about $0.42\%$ of the MSE, against about $8.6\%$ in the other direction for $Q_0$; with informative labels the gaps are about $7.1\%$ for $Q_0$ and $7.5\%$ for $Q_2$. At $\lambda=1/5$ with priority $111,000,011,001$ and fair labels, the gap for $Q_2$ is about $0.8\%$. The theorem is an existence statement at $n=6$; it gives no asymptotic rate for the regret of a fixed threshold rule.

\section{Discussion and limitations}
The fixed-design and selection problems have different quantifiers. A uniform upper bound limits the cost of any specified design but may discard precisely the assignment information that determines the best one. Appendix~\ref{sec:kstar} gives a sufficient condition for preserving an optimum and Appendix~\ref{sec:general} treats general labels. The unrestricted parity lower bound is design specific. No guarantee for estimated weights is asserted. 
\paragraph{Limitations.}
The sharp rates hold in the random-label model and extend only to signal with $\epsilon^2\lesssim L/n+T$; for informative labels Proposition~\ref{prop:stab} isolates a target-side stability term $\E[\bar q_k^{\,2}]$ but does not determine its order in $k$. The finite-class bound carries a factor $\binom d2^2$ whose necessity is not established, so it gives no uniform statement for classes that grow with $n$, and no bound in terms of VC dimension is proved. On the real line a factor $1+\log(m/L)$ separates the upper bound from the lower bound when $L<m$. The persistent $\Theta(1/n)$ regret of weight-law selection is shown for a constructed learner that reads the design through its training size, not for an ERM; for threshold ERM the reversal is established only by exact computation at $n=6$. All results assume known population weights and do not cover estimated or self-normalized weights.
\section{Conclusion}
For importance-weighted $k$-fold cross-validation with a known density ratio and fair labels, the error splits exactly into a diagonal term $(1+2\chisq)/(4n)$, which does not depend on the fold count, and the quadratic form $\frac{k-1}{4k}\ip{w}{K_{n,k}w}$ in a kernel that depends on the source, the learner and the design but not on the target (Theorem~\ref{thm:kernel}). Every statement about how shift changes the choice of $k$ in this model is a statement about that quadratic form.

Three conclusions follow. First, how the kernel concentrates decides the rate. Over unrestricted learners the form can be as large as $\min\{1,L/m\}$, so the worst case is of order $L/n+\min\{1,L/m\}$ (Theorem~\ref{thm:rate}). For a fixed finite class under ERM with a fixed priority, a nonzero kernel value requires two simultaneous near ties, one on the shared training data and one on a private block. This caps the form at order $T=L/\sqrt{(L+n)(L+m)}$ and gives MSE of order $L/n+T$, which one threshold rule attains (Theorem~\ref{thm:finite}). At $L=1$ this is $O(\sqrt k/n)$, the order of the lower bound of \citet{nachum2026majority}. Second, the random-label calculation is stable only up to signal of the same order as the error itself. Theorem~\ref{thm:near} keeps the rate while $\epsilon^2\lesssim L/n+T$. Beyond that, the signal enters through target-weighted disagreement between fold and full-sample hypotheses (Proposition~\ref{prop:stab}), and a two-hypothesis example shows that this term need not vanish at fixed $\epsilon$. Third, the law of $w(X)$ does not determine $\ip{w}{F_kw}$. Hence no rule that sees the target only through its weight distribution, such as one based on an effective sample size, can select the fold count correctly for every target. For a constructed learner the unavoidable regret is $\frac18a_p^2\sim 1/(2\pi n)$, a constant fraction of the oracle error (Theorem~\ref{thm:regret}). For threshold ERM at $n=6$ and $\lambda\in\{7/10,99/100\}$ the reversal occurs for every priority order under informative labels (Theorem~\ref{thm:reversal}).

The results are limited to known population weights and to the random-label benchmark with its near-fair extension. They do not give rates for informative labels, for estimated or self-normalized weights, or for classes whose size grows with $n$.
\section*{Reproducibility}
The code will be released upon request.

\bibliographystyle{plainnat}
\bibliography{refs}

\appendix
\section{Exact enumeration}
\begin{algorithm}[H]
\caption{Integer comparison for a fixed label law and priority order}\label{alg:exact}
\begin{enumerate}[leftmargin=*]
\item Initialize a zero $3\times3$ matrix $M_k$ for each $k\in\{2,3,6\}$.
\item For each ordered sample $z\in(\{0,1,2\}\times\{0,1\})^6$:
\begin{enumerate}
\item Compute $p_z$ and fit the first empirical minimizer to $z$. Form $B$ from its conditional errors.
\item For each $k$, initialize $A=0$. For each consecutive block of size $6/k$, fit the first empirical minimizer to the complement and increment $A_x$ for every held-out mistake at $x$.
\item For each design use its own $A$ to update $M_k\gets M_k+p_z(bA-2B)(bA-2B)^\top$.
\end{enumerate}
\item For each $r/s\in\{99/100,7/10,1/5\}$ and $t\in\{0,2\}$ set $c_x=s-r+3r\1\{x=t\}$. Return all minimizers of $c^\top M_k c$ and divide each score by $(3b)^6(6sb)^2$ to report MSE.
\end{enumerate}
\end{algorithm}
The implementation stores the three diagonal and three doubled off-diagonal entries of each symmetric matrix. It caches fits on repeated subsamples and processes all priority orders together. Neither optimization changes the sum.
\section{How a shift changes the fold covariance}
\label{sec:perturb}

Write $\Cov^w=\Cov(\hL^w_1,\hL^w_2)$, so that $\Cov^1=\frac14\bar K$. Let
\[
  \lambda_+=\sup_{v\in\Ltwoz,\ \|v\|=1}\ip{v}{Kv},\qquad
  \lambda_-=\inf_{v\in\Ltwoz,\ \|v\|=1}\ip{v}{Kv},
\]
the extreme points of the spectrum of $\Pi K\Pi$ on $\Ltwoz$. By
Lemma~\ref{lem:props}(d), $|\lambda_\pm|\le1$. Here and in
Theorem~\ref{thm:local} we assume that $P$ is not a point mass, so that
$\Ltwoz\neq\{0\}$ and $\lambda_\pm$ are defined. If $P$ is a point mass, the
only admissible density ratio is $w\equiv1$, and there is nothing to prove.

\begin{theorem}[Exact perturbation identity and two-sided bound]
\label{thm:perturb}
For every admissible $w\in\Ltwo$, with $v=w-1$,
\begin{equation}
\label{eq:perturb}
  4\bigl(\Cov^w-\Cov^1\bigr)=2\ip{g}{v}+\ip{v}{Kv},
\end{equation}
and consequently
\begin{equation}
\label{eq:bound}
  -2\|g\|\sqrt{\chisq}+\lambda_-\chisq
  \;\le\;4\bigl(\Cov^w-\Cov^1\bigr)\;\le\;
  2\|g\|\sqrt{\chisq}+\lambda_+\chisq .
\end{equation}
\end{theorem}

\begin{proof}
By symmetry of $K$, $\ip{1+v}{K(1+v)}=\bar K+2\ip{K1}{v}+\ip{v}{Kv}$. Since
$v\in\Ltwoz$, $\ip{K1}{v}=\ip{K1-\bar K}{v}=\ip{g}{v}$, which gives
\eqref{eq:perturb} by Theorem~\ref{thm:kernel}. Cauchy--Schwarz gives
$|\ip{g}{v}|\le\|g\|\,\|v\|$; the definition of $\lambda_\pm$ gives
$\lambda_-\|v\|^2\le\ip{v}{Kv}\le\lambda_+\|v\|^2$. Then apply~\eqref{eq:chi}.
\end{proof}

By Theorem~\ref{thm:spectrum}, $\|g\|,|\lambda_\pm|\le1/m$. Thus $|\Cov^w-\Cov^1|\le(2\sqrt{\chisq}+\chisq)/(4m)$.

\begin{theorem}[Sharpness as the shift vanishes]
\label{thm:local}
For $C\ge0$ let
\[
s(C)=\sup\bigl\{\Cov^w-\Cov^1:\ w\ \text{admissible},\ \chisq\le C\bigr\}.
\]
\begin{enumerate}[label=(\alph*),leftmargin=*]
\item For all $C\ge0$, $s(C)\le\frac12\|g\|\sqrt C+\frac14\max(\lambda_+,0)\,C$.
\item If $g\neq0$, then $|s(C)-\frac12\|g\|\sqrt C|\le\frac{C}{4m}$ for all
$C\le(\|g\|/\|g\|_\infty)^2$. In particular $s(C)=\frac12\|g\|\sqrt C+O(C)$.
\item If $g=0$, then $s(C)/C\to\frac14\max(\lambda_+,0)$ as $C\downarrow0$.
\end{enumerate}
\end{theorem}

\begin{proof}
(a) is the upper half of~\eqref{eq:bound}, with $\lambda_+C$ replaced by
$\max(\lambda_+,0)C$ when $\lambda_+<0$.

(b) $|K|\le1$ gives $|K1|\le1$ and $\|g\|_\infty\le2$. Let
$v=\sqrt C\,g/\|g\|$. Then $v\in\Ltwoz$, $\|v\|^2=C$, and $w=1+v\ge0$ whenever
$\sqrt C\,\|g\|_\infty/\|g\|\le1$. By~\eqref{eq:perturb},
$4(\Cov^w-\Cov^1)=2\sqrt C\|g\|+C\ip{\hat g}{K\hat g}$ with $\hat g=g/\|g\|$,
and $\ip{\hat g}{K\hat g}\ge-1/m$. Hence $s(C)\ge\frac12\|g\|\sqrt C-\frac{C}{4m}$.
The matching upper bound is (a) with $\max(\lambda_+,0)\le1/m$.

(c) If $\lambda_+\le0$, then (a) gives $s(C)\le0$, and $w\equiv1$ gives
$s(C)\ge0$. If $\lambda_+>0$, fix $\varepsilon\in(0,\lambda_+)$. Bounded
functions are dense in $\Ltwoz$: truncate, then subtract the mean. The quadratic
form is continuous because $K$ is bounded. So there is a bounded
$\varphi\in\Ltwoz$ with $\|\varphi\|=1$ and
$\ip{\varphi}{K\varphi}\ge\lambda_+-\varepsilon$. For
$C\le\|\varphi\|_\infty^{-2}$, $w=1+\sqrt C\varphi$ is admissible with
$\chisq=C$. By~\eqref{eq:perturb} with $g=0$,
$4(\Cov^w-\Cov^1)=C\ip{\varphi}{K\varphi}$, so
$\liminf_{C\downarrow0}s(C)/C\ge(\lambda_+-\varepsilon)/4$. Combine with (a)
and let $\varepsilon\to0$.
\end{proof}

% ---------------------------------------------------------------------
\section{When is IWCV insensitive to the shift?}
\label{sec:iff}

\begin{theorem}[Characterisation of shift invariance]
\label{thm:iff}
For fixed $(P,\cA,n,k)$ the following are equivalent.
\begin{enumerate}[label=(\roman*),leftmargin=*]
\item $\Cov^w=\Cov^1$ for every bounded admissible density ratio $w$.
\item $g=0$ and $\ip{v}{Kv}=0$ for every $v\in\Ltwoz$.
\item $K_{n,k}(x,x')=\bar K$ for $P\otimes P$-almost every $(x,x')$.
\end{enumerate}
Under (iii), $\MSE^w_{\mathrm{CV}}(\cA,k)=\MSE^1_{\mathrm{CV}}(\cA,k)+
\chisq/(2n)$ for every admissible $w\in\Ltwo$.
\end{theorem}

\begin{proof}
(iii)$\Rightarrow$(i): then $\ip{w}{Kw}=\bar K(\E_Pw)^2=\bar K$.

(i)$\Rightarrow$(ii): let $v\in\Ltwoz$ be bounded. For
$|t|\le\|v\|_\infty^{-1}$, $w=1+tv$ is bounded and admissible.
By~\eqref{eq:perturb}, $2t\ip{g}{v}+t^2\ip{v}{Kv}=0$ for all such $t$, so both
coefficients vanish. Since bounded functions are dense in $\Ltwoz$ and
$g\in\Ltwoz$, $\ip{g}{v}=0$ for all bounded $v\in\Ltwoz$ forces $g=0$. The
quadratic form $v\mapsto\ip{v}{Kv}$ is continuous on $\Ltwoz$ and vanishes on
a dense subset, so it vanishes on all of $\Ltwoz$.

(ii)$\Rightarrow$(iii): by symmetry and polarisation,
$\ip{u}{Kv}=\frac12\bigl(\ip{u+v}{K(u+v)}-\ip{u}{Ku}-\ip{v}{Kv}\bigr)=0$ for
all $u,v\in\Ltwoz$, i.e.\ $\Pi K\Pi=0$. Also $K1=\bar K+g=\bar K\,1$. For
$f\in\Ltwo$ write $f=\ip{f}{1}1+\Pi f$. Then
$K\Pi f=\ip{K\Pi f}{1}1+\Pi K\Pi f=\ip{\Pi f}{K1}1=\bar K\ip{\Pi f}{1}1=0$.
Hence $Kf=\ip{f}{1}\,\bar K\,1$ for all $f$, i.e.\ $K$ is the integral
operator with constant kernel $\bar K$. A Hilbert--Schmidt operator determines
its kernel in $L^2(P\otimes P)$, so (iii) holds.

The final claim follows from Theorem~\ref{thm:kernel}: under (iii) the second
term of~\eqref{eq:main} equals $\frac{k-1}{4k}\bar K$ for every $w$, and the
first term exceeds its value at $w\equiv1$ by $\chisq/(2n)$.
\end{proof}

\begin{corollary}[Constant hypotheses chosen from the labels, including majority]
\label{cor:labelonly}
Suppose that every hypothesis $\cA$ outputs is a constant function of $x$, and
that the constant depends on the training sample only through its labels.
Then $K_{n,k}\equiv\E[u_au_b]$ is constant, and for every admissible
$w\in\Ltwo$ and every $k\mid n$,
\[
  \MSE^w_{\mathrm{CV}}(\cA,k)=\MSE^1_{\mathrm{CV}}(\cA,k)+\frac{\chisq}{2n}.
\]
In particular $\argmin_{k\mid n}\MSE^w_{\mathrm{CV}}=\argmin_{k\mid n}
\MSE^1_{\mathrm{CV}}$, so shift does not change the optimal number of folds.
\end{corollary}

\begin{proof}
Here $\sigma_{-i}$ is a constant determined by the labels outside $I_i$, so
$u_au_b=s_as_b\sigma_{-1}\sigma_{-2}$ is a function of the labels alone. The
labels are independent of the inputs, so the conditional expectation in
Definition~\ref{def:kernel} does not depend on $(x,x')$. Apply
Theorem~\ref{thm:iff}.
\end{proof}

\begin{remark}[A direct proof]
Under the hypotheses of Corollary~\ref{cor:labelonly} the identity also
follows by conditioning on the labels $Y^n$. Given $Y^n$ the indicators $e_j$
are fixed, and $\hL^w_{\mathrm{CV}}=\frac1n\sum_jw(x_j)e_j$. Hence
$\E[\hL^w_{\mathrm{CV}}\mid Y^n]=\hL^1_{\mathrm{CV}}$ and
$\Var(\hL^w_{\mathrm{CV}}\mid Y^n)=\frac{\chisq}{n^2}\sum_je_j$. Taking
expectations, with $\E e_j=\frac12$, gives the corollary. For majority,
$\bar K=\gamma(n,m)=\E[s_as_b\sigma_{-1}\sigma_{-2}]$, the label-only quantity
studied by \citet{nachum2026majority}.
\end{remark}

\begin{example}[The kernel, not the learner, decides invariance]
\label{ex:labelonly-x}
Fix a measurable $f:\cX\to\{0,1\}$ and let $\varphi=2f-1$.
\begin{enumerate}[label=(\alph*),leftmargin=*]
\item \emph{A fixed classifier.} Let $\cA(S)=f$ for every $S$, so
$\sigma_{-i}=\varphi$ for all $i$. Then
$u_au_b=s_as_b\varphi(x_a)\varphi(x_b)$, and since $s_a,s_b$ are independent
fair signs, independent of the inputs, $K_{n,k}\equiv0$. The kernel is
constant, so by Theorem~\ref{thm:iff} the fold covariance is shift-invariant
(it is $0$), although the output depends on $x$.
\item \emph{Training on labels alone, with an $x$-dependent output.} Let
$\cA(S)=f$ if the majority algorithm applied to $S$ outputs $1$, and $1-f$
otherwise. The algorithm uses only the labels of $S$. With $c_{-i}\in\{\pm1\}$
the signed majority output on $S_{-i}$, $\sigma_{-i}=c_{-i}\varphi$, so
$u_au_b=s_as_bc_{-1}c_{-2}\varphi(x_a)\varphi(x_b)$. Since the labels are
independent of the inputs,
\[
  K_{n,k}(x,x')=\gamma(n,m)\,\varphi(x)\varphi(x'),\qquad
  \ip{w}{K_{n,k}w}=\gamma(n,m)\,\bigl(\E_Q\varphi\bigr)^2 ,
\]
with $\gamma(n,m)=\E[s_as_bc_{-1}c_{-2}]$ as for majority. If $\gamma(n,m)\neq0$
and $\varphi$ is not $P$-a.e.\ constant, then the kernel is not constant, and
\[
  \MSE^w_{\mathrm{CV}}(\cA,k)=\frac{1+2\chisq}{4n}+\frac{k-1}{4k}\,
  \gamma(n,m)\,\bigl(\E_Q\varphi\bigr)^2 .
\]
The shift then enters through $\E_Q\varphi$ as well as through $\chi^2$. For
instance, if $\E_P\varphi=0$ the unshifted fold covariance is $0$, while a
shift with $\E_Q\varphi\neq0$ makes it positive whenever $\gamma(n,m)>0$.
\end{enumerate}
\end{example}

\section{When does the optimal fold count persist?}\label{sec:kstar}
Write $F_k=(k-1)K_{n,k}/k$. By~\eqref{eq:main}, $k^\star(w)$ minimizes $\ip{w}{F_kw}$ over $\mathcal K_n$. A change in the order of two suboptimal designs need not affect this set. We therefore compare each competitor directly with a source minimizer $k_0$.

\begin{proposition}[Pairwise robustness certificate]\label{prop:pair}
For $k\ne k_0$ define $D_k=F_k-F_{k_0}$, $\delta_k=\ip{1}{D_k1}$, $d_k=\Pi D_k1$, and $b_k=\max\{0,-\inf\operatorname{spec}(\Pi D_k\Pi)\}$ on $L^2(P)$. If
\[
 2\|d_k\|\sqrt C+b_k C<\delta_k\qquad(k\ne k_0),
\]
then $k^\star(w)=\{k_0\}$ for every shift of divergence at most $C$. Moreover $k_0$ remains a minimizer under every admissible square-integrable shift if and only if each $D_k$ is copositive, meaning $\ip{f}{D_kf}\ge0$ for every nonnegative $f\in L^2(P)$.
\end{proposition}
\begin{proof}
Four times the MSE gap equals
$\delta_k+2\ip{d_k}{v}+\ip{v}{D_kv}$, which is at least $\delta_k-2\|d_k\|\sqrt C-b_k C$. For the second claim, every nonzero nonnegative $f$ has strictly positive finite mean and $f/\E_Pf$ is admissible. Homogeneity gives both directions.
\end{proof}

This comparison retains cancellation between kernels. For a positive gap and $\|d_k\|+b_k>0$, the sufficient condition is
$\sqrt C<\delta_k/(\|d_k\|+\sqrt{\|d_k\|^2+b_k\delta_k})$. A positive gap with both coefficients zero imposes no restriction. Pointwise nonnegativity of $D_k$ suffices for copositivity. On a finite partition with positive cell probabilities, restriction to cellwise constant weights gives the same test on the matrix of conditional cell-pair means, since the quadratic form is then $q^\top D_{k,\mathrm{cells}}q$ for the target mass vector $q$. The certificate requires the kernels, which depend on the unknown learner--source pair, so it is a structural statement rather than a procedure.

\section{What survives with informative labels?}\label{sec:general}
Return to arbitrary shared $\eta$. The full-sample target risk is now potentially random. We give a decomposition that keeps its dependence on the validation errors. Index the held-out errors for a design by $e_{j,k}$ and write $r_S=r_{\cA(S^n)}$. Define
\[
 a_k(x)=\E[e_{1,k}\mid X_1=x],\quad
 B_k(x,x')=\frac{1}{n(n-1)}\sum_{i\ne j}
 \E[e_{i,k}e_{j,k}\mid X_i=x,X_j=x'],
\]
\[
 G_k(x,x')=\frac1n\sum_i\E[e_{i,k}r_S(x')\mid X_i=x],\qquad
 H(x,x')=\E[r_S(x)r_S(x')].
\]
The conditional averages integrate out the other observations and labels. Let $M_{a_k}$ denote multiplication by $a_k$, and identify bounded kernels with their integral operators.
\begin{proposition}\label{prop:general}
For any admissible $w\in L^2(P)$,
\[
 \MSE^w_{\mathrm{CV}}(\cA,k)=\ip{w}{J_kw},\qquad
 J_k=\frac1n M_{a_k}+\frac{n-1}{n}B_k-G_k-G_k^*+H.
\]
The mean signed error is $\ip{w}{a_k-\E r_S}$. Proposition~\ref{prop:pair} holds with $D_k=J_k-J_{k_0}$ and the corresponding recomputed coefficients.
\end{proposition}
\begin{proof}
Expand the square. Since $e_{i,k}^2=e_{i,k}$ and the marginal law of each held-out pair is the same, the diagonal contribution is $\E_P[w^2a_k]/n$. Independence of distinct inputs and conditioning on them give the $B_k$ term. In the mixed term integrate $r_S(x')$ against $w(x')dP(x')$ and condition on $X_i$. This gives $-2\ip{w}{G_kw}$. Squaring the full-sample risk gives the last term. Bounded errors and square-integrable weights justify each integral. The first moment follows by the same conditioning. The comparison proof uses only a bounded self-adjoint difference and now applies to the MSE gap itself.
\end{proof}

In the fair-label case $a_k=1/2$ and $r_S=1/2$. The diagonal part is common to all designs. In general $a_k$ depends on training size, and multiplication by $a_k$ need not be compact. Thus the pairwise comparison survives even though the fair-label spectral bound has no immediate analogue for $J_k$. Proposition~\ref{prop:general} is an identity; we derive no rate from it beyond Proposition~\ref{prop:stab}.

\end{document}